\documentclass[11pt,a4paper]{article}

\usepackage[margin=30mm]{geometry}
\usepackage{microtype}
\usepackage{graphicx}
\usepackage{amsmath,amssymb,amsthm}
\usepackage{xcolor}
\usepackage{authblk}
\usepackage{cite}
\usepackage{hyperref}

\title{Universal Approximation by 1-Lipschitz Networks: The Vector-Valued Case}

\author[1]{Davide Murari\thanks{\href{mailto:dm2011@cam.ac.uk}{dm2011@cam.ac.uk}}}
\author[2]{Takashi Furuya}
\author[1]{Carola-Bibiane Sch\"onlieb}

\affil[1]{Department of Applied Mathematics and Theoretical Physics, University of Cambridge, United Kingdom}
\affil[2]{Faculty of Life and Medical Sciences, Doshisha University, RIKEN AIP, Japan}

\date{}

\newtheorem{theorem}{Theorem}[section]
\newtheorem{corollary}[theorem]{Corollary}
\newtheorem{lemma}[theorem]{Lemma}
\newtheorem{definition}{Definition}[section]
\newtheorem{proposition}{Proposition}[section]
\newtheorem{remark}{Remark}[section]

\newcommand{\prox}{\operatorname{prox}}
\newcommand{\env}{\operatorname{env}}
\newcommand{\R}{\mathbb{R}}

\begin{document}

\maketitle

\begin{abstract}
Lipschitz constraints control the sensitivity of neural networks to input perturbations and play an important role in robust learning and inverse problems. A natural question is which functions these networks can approximate while preserving the Lipschitz bound. While universal approximation has been established for several scalar-valued 1-Lipschitz architectures, the vector-valued case remains challenging. Indeed, approximating the output components separately generally fails to preserve the Euclidean $1$-Lipschitz constraint. In this work, we develop a general constructive framework for universal approximation of vector-valued 1-Lipschitz functions under explicitly enforceable Euclidean Lipschitz constraints. We derive four sufficient conditions under which a family of $1$-Lipschitz maps is dense in the class of vector-valued $1$-Lipschitz functions. Our proof builds on an explicit Kirszbraun extension theorem, which allows us to represent a $1$-Lipschitz interpolant through the reflected proximal map of a convex piecewise-affine function. We then approximate this map using elementary nonexpansive operations. By verifying the four sufficient conditions, we establish universality for nonexpansive residual networks, GroupSort networks, deep spline networks, and absolute-value networks. A weaker version of our conditions also establishes universality for spectrally constrained ReLU networks. Finally, our constructive approach yields quantitative approximation bounds relating the required network width and depth to the approximation accuracy.
\end{abstract}

\section{Introduction}

Controlling the sensitivity of neural networks to input perturbations is important whenever their predictions are used in settings requiring robustness or stability. A natural way to impose such control is through a Lipschitz constraint. For $L>0$, a map $f:\mathbb R^n\to\mathbb R^m$ is $L$-Lipschitz with respect to the Euclidean norm if
\begin{equation}\label{eq:1LipEuc}
  \|f(x)-f(y)\|_2\leq L\|x-y\|_2,
  \qquad x,y\in\mathbb R^n.
\end{equation}
In this work, we focus on $1$-Lipschitz maps, also referred to as nonexpansive maps, for two reasons. First, they are closed under composition, allowing us to design $1$-Lipschitz neural networks by imposing nonexpansiveness on each layer. Second, any $L$-Lipschitz map $f$ can be recovered by rescaling the $1$-Lipschitz map $\tilde f:=f/L$. Hence, we can restrict our attention to $1$-Lipschitz maps without loss of generality.

Lipschitz control has found applications in certified adversarial robustness, where it relates perturbation size to variations in classification scores \cite{cisse2017parseval,tsuzuku2018lipschitz}, and in Wasserstein generative adversarial networks, whose critics are required to be $1$-Lipschitz \cite{arjovsky2017wasserstein}. It is also relevant to learned iterative methods for inverse problems. For example, in hybrid iterative reconstruction methods such as Plug-and-Play, the convergence analysis often relies on the $1$-Lipschitz constraint of the denoiser or stronger averagedness properties \cite{hertrich2021convolutional,sherry}. These applications make it important to understand not only how the Lipschitz constraint can be enforced, but also which functions can be approximated without violating it.

A common approach is to enforce nonexpansiveness at the level of individual layers. For feedforward networks, this can be achieved by combining affine maps $x\mapsto Wx+b$ with $\|W\|_2\leq1$ and $1$-Lipschitz activation functions. The spectral norm constraint can be handled through spectral normalisation, typically using power iterations to estimate the spectral norm, or through suitable parametrisations of norm-constrained and orthogonal operators \cite{miyato2018spectral,brauLip}. The choice of activation is equally important. While standard activation functions such as $\mathrm{ReLU}$ are $1$-Lipschitz, several alternatives have been proposed to improve expressivity under Lipschitz constraints, including the absolute value \cite{massucco}, $\mathrm{MaxMin}$ \cite{chernodub2016,anil,tanielian2021approximating}, and learnable piecewise-affine splines \cite{aziznejad2020,neumayer,ducotterd2024}. It is also possible to design $1$-Lipschitz residual layers. One such family relies on gradient steps of convex potentials of the form
\begin{equation*}
  x\longmapsto x- W^\top\operatorname{ReLU}(Wx+b),
  \qquad 0\leq\|W\|_2^2\leq2,
\end{equation*}
which provide a direct connection with convex optimisation and stable discretisations of dynamical systems \cite{meunier22a,sherry,murari2025approximation}. By contrast, gradient and Jacobian regularisation techniques aim to control the Lipschitz constant during training \cite{gulrajani2017,petzka2018,pesquet2021,bungert2021}. However, these approaches generally do not guarantee that the resulting network is globally $1$-Lipschitz. Global Lipschitz guarantees can also be obtained without constraining each layer to be nonexpansive, for instance through semidefinite constraints coupling the weight matrices of different layers \cite{pauli2022,wang2023}. In this work, we focus on layerwise constraints and investigate their effect on the approximation capabilities of the resulting networks.

Several approximation results have been established for Lipschitz neural networks with \emph{scalar-valued} outputs. These works show that specific classes of $1$-Lipschitz architectures can approximate any target $1$-Lipschitz scalar function on any compact set to arbitrary accuracy; i.e., they are \textit{universal}. Anil et al.\ \cite{anil} established universality of GroupSort
networks with mixed-norm constraints on the weight matrices
using a restricted Stone--Weierstrass argument. Tanielian and
Biau \cite{tanielian2021approximating} subsequently derived
representation results and quantitative bounds under the
same norm constraints. Neumayer et al.\ \cite{neumayer} showed that suitably chosen learnable splines are maximally expressive among componentwise $1$-Lipschitz activations under the corresponding weight constraints. More recently, universal approximation in the scalar Euclidean $1$-Lipschitz class has been established for residual networks based on convex gradient steps, including a fixed-width variant \cite{murari2025approximation}. Hong et al.  \cite{hong2026closed} also established universal approximation results for scalar-valued Lipschitz functions based on the McShane--Whitney extension formula, with explicit Lipschitz ReLU network realisations. These developments also reveal that norm constraints cannot be analysed independently of the nonlinearity. For example, standard spectrally constrained $\mathrm{ReLU}$ networks exhibit exact representation obstructions even for elementary $1$-Lipschitz functions \cite{anil}. However, these scalar-valued arguments do not directly address the joint Euclidean Lipschitz constraint for vector-valued maps.

Indeed, if $f=(f_1,\ldots,f_m):\mathbb R^n\to\mathbb R^m$ is $1$-Lipschitz, then every component $f_j$ is $1$-Lipschitz. Nevertheless, when constructing scalar $1$-Lipschitz approximants $N_j:\mathbb R^n\to\mathbb R$ independently and setting $N=(N_1,\ldots,N_m)$, the componentwise Lipschitz bounds give
\begin{equation*}
  \|N(x)-N(y)\|_2^2
  =\sum_{j=1}^m|N_j(x)-N_j(y)|^2
  \leq m\|x-y\|_2^2.
\end{equation*}
Hence, without further information on the joint behaviour of the components, the best Lipschitz bound that can be guaranteed for $N$ is $\sqrt m$. This bound is sharp, as shown by the function $N(x)=(e_1^\top x)1_m$, where $e_1\in\mathbb R^n$ is the first canonical basis vector and $1_m\in\mathbb R^m$ is the vector of ones. By contrast, extending scalar universality to vector-valued functions equipped with the $\ell^\infty$ metric in the output space is immediate, as already observed in several works \cite{anil,murari2025approximation}. The difficulty with the Euclidean metric arises from the coupling between the output components, which is lost under independent approximation. Furthermore, the approximation arguments developed in \cite{anil}, and subsequently adopted in several other works, rely on properties specific to scalar-valued $1$-Lipschitz functions, such as closure under pointwise maxima and minima. These arguments do not directly extend to the vector-valued setting with the Euclidean norm. Although generalisations of the Stone--Weierstrass theorem to vector-valued functions exist~\cite{prolla1997approximation}, the associated closure properties involve convex combinations with input-dependent coefficients, which do not, in general, preserve the $1$-Lipschitz constraint. This motivates a different approximation strategy based on the Kirszbraun extension theorem.

Very recently, Goujon~\cite{goujon2026universalitycertifiably1lipschitzrelu} established universality of $1$-Lipschitz feedforward ReLU networks with norm-constrained weights for vector-valued Euclidean $1$-Lipschitz functions. The proof relies on finite-data interpolation in a lifted space, using a sequence of proximal maps. Our construction also uses lifting and finite-data interpolation, but proceeds through an explicit Kirszbraun extension represented by a single reflected proximal map. This leads to an architecture-independent universality principle and quantitative approximation bounds for several network families.

\paragraph{Main contributions.} We establish a general approximation principle for vector-valued $1$-Lipschitz maps between Euclidean spaces. We identify four structural properties sufficient for universality of a family of nonexpansive models: (i) inclusion of all affine nonexpansive maps, (ii) representation of the scalar absolute value, (iii) closure under composition, and (iv) the ability to realise parallel compositions on compact sets. Our proof reduces universal approximation to the interpolation of finite $1$-Lipschitz-compatible datasets and exploits an explicit form of the Kirszbraun extension theorem to represent an interpolant via a reflected proximal map. We then show that the four structural properties allow us to approximate this map using elementary nonexpansive operations. By verifying these properties, we prove universality for four previously considered neural network architectures: gradient-descent-type residual networks, GroupSort networks, deep spline networks, and absolute-value networks. 
We further show that exact representation of the absolute value can be relaxed to uniform approximation on compact sets. Using this weaker condition, we establish universality for spectrally constrained ReLU networks. Our constructive approach also yields quantitative approximation bounds. For fixed input and output dimensions, network width and depth of order $O(\varepsilon^{-(n+2)})$ suffice for approximation accuracy $\varepsilon$.

\paragraph{Outline of the paper.} Section \ref{sec:lipschitz-extension} introduces the necessary background from convex analysis and the interpolation result underpinning our theory. In Section \ref{sec:abstract-universality}, we prove the abstract universal approximation theorem, which we then apply to four neural network architectures in Section \ref{sec:network-universality}. Section \ref{sec:limitations-and-rates} derives quantitative approximation bounds and discusses the limitations and possible extensions of our construction.

\section{Lipschitz extensions via proximal maps}\label{sec:lipschitz-extension}

We begin by recalling how the problem of universal approximation of $1$-Lipschitz functions can be reduced to the interpolation of finite datasets. We then revisit the explicit Kirszbraun extension theorem of Azagra, Le Gruyer, and Mudarra~\cite{kirsz} and show that, for finite datasets, their construction admits a representation in terms of the reflected proximal map of a convex piecewise-affine function. This representation is the starting point for the abstract universality theory developed in the next section.

For $n,m\ge 1$, we denote by $\mathrm{Lip}_1(\R^n;\R^m)$ the $1$-Lipschitz functions from $\R^n$ to $\R^m$, i.e.,
\[
\mathrm{Lip}_1(\R^n;\R^m):=\{f:\R^n\to\R^m\,\mid\,\|f(y)-f(x)\|_2\leq \|y-x\|_2,\,\,\forall x,y\in\R^n\}.
\]
We use the notation $\mathrm{Lip}_1(K;\R^m)$, for $K\subseteq\R^n$, to denote the set
\[
\mathrm{Lip}_1(K;\R^m)
:=
\left\{
f|_K \mid f\in\mathrm{Lip}_1(\R^n;\R^m)
\right\}.
\]
By Kirszbraun's extension theorem \cite{Kirszbraun1934,kirsz}, this coincides with the set of all $1$-Lipschitz functions from $K$ to $\R^m$, where $K$ is equipped with the Euclidean metric of $\R^n$.

\begin{proposition}[Universality and finite-data interpolation]
\label{prop:finite-interpolation}
Let $\mathcal N(n,m)\subseteq
\operatorname{Lip}_1(\R^n;\R^m)$. The following statements are equivalent:
\begin{enumerate}
    \item For every compact $K\subset\R^n$, every $f\in\operatorname{Lip}_1(K;\R^m)$, and every $\varepsilon>0$, there exists $N\in\mathcal N(n,m)$ such that
    \[
        \sup_{x\in K}\|f(x)-N(x)\|_2<\varepsilon.
    \]

    \item For every finite set $\{x_1,\ldots,x_M\}\subset\R^n$, every collection $\{y_1,\ldots,y_M\}\subset\R^m$ satisfying
    \[
        \|y_i-y_j\|_2\le\|x_i-x_j\|_2,
        \qquad i,j=1,\ldots,M,
    \]
    and every $\delta>0$, there exists $N\in\mathcal N(n,m)$ such that
    \[
        \max_{1\le i\le M}\|N(x_i)-y_i\|_2<\delta.
    \]
\end{enumerate}
\end{proposition}

\begin{proof}
The first statement immediately implies the second by considering the finite compact set $K=\{x_1,\ldots,x_M\}$, the $1$-Lipschitz map $f(x_i)=y_i$, and $\varepsilon=\delta$:
\[
\varepsilon=\delta>\sup_{x\in K}\|f(x)-N(x)\|_2  = \max_{1\le i\le M}\|N(x_i)-f(x_i)\|_2 =\max_{1\le i\le M}\|N(x_i)-y_i\|_2.
\]

Conversely, let $K\subset\R^n$ be compact and $f\in\operatorname{Lip}_1(K;\R^m)$. For any $\rho>0$, choose a finite $\rho$-net $\{x_1,\ldots,x_M\}\subset K$. By the second statement, for every $\delta>0$, there exists $N\in\mathcal N(n,m)$ satisfying
\[
    \max_{1\le i\le M}\|N(x_i)-f(x_i)\|_2<\delta.
\]
For every $x\in K$, choose $x_i$ such that $\|x-x_i\|_2\le\rho$. Since both $f$ and $N$ are $1$-Lipschitz,
\[
\begin{aligned}
    \|f(x)-N(x)\|_2
    &\le \|f(x)-f(x_i)\|_2
       +\|f(x_i)-N(x_i)\|_2+\|N(x_i)-N(x)\|_2\\
    &<2\rho+\delta.
\end{aligned}
\]
Choosing $\rho,\delta>0$ sufficiently small establishes the first statement.
\end{proof}

This result motivates our focus on constructing approximate interpolants of finite $1$-Lipschitz compatible datasets. Since our goal is to establish universality for arbitrary $1$-Lipschitz functions, we consider general $\rho$-nets rather than interpolation sets adapted to the structure of the target function. We discuss the potential advantages of more efficient interpolation sets in Section~\ref{sec:limitations-and-rates}. 
Our construction relies on the explicit version of Kirszbraun's extension theorem established by Azagra, Le Gruyer, and Mudarra~\cite{kirsz}. We recall their result in a form adapted to our setting, emphasising its interpretation as a nonexpansive gradient step. The original result holds more generally for Lipschitz maps between Hilbert spaces, defined on
arbitrary subsets of the domain.

\begin{theorem}[Explicit Kirszbraun extension {\cite{kirsz}}]
\label{thm:explicit-kirszbraun}
Let $K=\{x_1,\ldots,x_M\}\subset\R^n$ and
$f:K\to\R^m$, with $f(x_i)=y_i$, satisfy $\|y_i-y_j\|_2\le\|x_i-x_j\|_2$, for all $i,j=1,\ldots,M$. Define $g:\R^{n+m}\to\R$ by
\begin{equation}\label{eq:g_potential}
    g(u,v)=
    \min_{1\le i\le M}
    \left\{
        \langle y_i,v\rangle
        +\frac12\|u-x_i\|^2_2
    \right\}
    +\frac12\|u\|^2_2+\|v\|^2_2,
\end{equation}
and let $g^{**}$ denote the convex envelope of $g$. Then $g^{**}$ is convex and continuously differentiable with $\operatorname{Lip}(\nabla g^{**} - I)\le 1$. Moreover, the map $\widetilde f=P\circ(\nabla g^{**})\circ E:\R^n\to\R^m$, where $E(x)=(x,0)$ and $P(u,v)=v$, is a globally $1$-Lipschitz extension of $f$, i.e., $\widetilde f(x_i)=y_i$ for all $i=1,\dots,M$ and $\widetilde f$ is $1$-Lipschitz.
\end{theorem}

\begin{corollary}[Nonexpansive gradient-step representation]
Let $g$ be defined as in Theorem~\ref{thm:explicit-kirszbraun}, and define
\begin{equation}\label{eq:phi-gradient}
    \Phi(z)=\frac12\left(\|z\|^2_2-g^{**}(z)\right),
    \qquad z=(u,v)\in\mathbb{R}^{n+m}.
\end{equation}
Then $\Phi$ is convex, continuously differentiable, and $\operatorname{Lip}(\nabla\Phi)\leq 1$. Moreover, the extension $\widetilde f$ in Theorem~\ref{thm:explicit-kirszbraun} admits the representation
\begin{equation}\label{eq:gradient-representation}
    \widetilde f=P\circ(I-2\nabla\Phi)\circ E:
    \R^n\to\R^m.
\end{equation}
\end{corollary}

\begin{proof}
Set $T=\nabla g^{**}-I$, which is $1$-Lipschitz
by Theorem~\ref{thm:explicit-kirszbraun}. Since
\[
    \nabla\Phi=\frac12(I-T),
\]
we have, for every $z,w\in\mathbb{R}^{n+m}$,
\[
\|\nabla\Phi(z)-\nabla\Phi(w)\|_2\leq \frac12\left(
\|z-w\|_2+\|T(z)-T(w)\|_2\right)\leq\|z-w\|_2.
\]
Furthermore,
\[
\langle\nabla\Phi(z)-\nabla\Phi(w),z-w\rangle=\frac12\left(
\|z-w\|_2^2
-\langle T(z)-T(w),z-w\rangle\right)\geq0,
\]
where the last inequality follows from the Cauchy--Schwarz inequality and the nonexpansiveness of $T$. Hence, $\nabla\Phi$ is monotone, so $\Phi$ is convex.

Finally,
\[
    I-2\nabla\Phi=\nabla g^{**}-I.
\]
Since $P\circ E=0$, we obtain
\[
    P\circ(I-2\nabla\Phi)\circ E
    =P\circ\nabla g^{**}\circ E
    =\widetilde f,
\]
which concludes the proof.
\end{proof}

The lifting--projection representation will play an important role in our subsequent construction. Indeed, it reduces the approximation of vector-valued $1$-Lipschitz functions to that of nonexpansive maps of the specific form $I-2\nabla\Phi$, where $\Phi$ is convex and has a $1$-Lipschitz gradient. In particular, $\nabla\Phi$ is firmly nonexpansive by the Baillon--Haddad theorem, so these maps possess additional structure beyond general nonexpansiveness. As we show next, they can be expressed as reflected proximal operators associated with convex piecewise-affine potentials, a representation that will be central to our constructive approximation theory.

\begin{remark}
Theorem \ref{thm:explicit-kirszbraun} provides a first path to universality. More precisely, if, for every $n,m\geq 1$, all the extensions $\widetilde f$ constructed therein belong to $\mathcal N(n,m)$, then $\mathcal N(n,m)$ is universal on compact sets.
\end{remark}

Rather than working directly with the gradient-step representation in \eqref{eq:gradient-representation}, we consider an equivalent formulation in terms of reflected proximal maps. This will prove valuable for our construction as it can be approximated iteratively by elementary nonexpansive maps. Recall that, for a proper, lower-semicontinuous convex function $r:\R^h\to\R\cup\{+\infty\}$, its proximal operator and Moreau envelope are defined, respectively, by
\[
\begin{aligned}
\prox_r(z)
&:=\operatorname*{argmin}_{u\in\R^h}
\left\{r(u)+\frac12\|u-z\|_2^2\right\},\\
\env r(z)
&:=\min_{u\in\R^h}
\left\{r(u)+\frac12\|u-z\|_2^2\right\}.
\end{aligned}
\]
The associated reflected proximal map is $R_r:=2\prox_r-I$. Moreover, the Fenchel conjugate of a function
$f:\R^h\to\R\cup\{+\infty\}$ is defined by
\[
    f^*(z):=\sup_{u\in\R^h}
    \{\langle z,u\rangle-f(u)\}.
\]
Its biconjugate is $f^{**}=(f^*)^*$. By the Fenchel--Moreau theorem, \cite[Theorem 13.37]{bauschke2017convex}, $f^{**}=f$ whenever $f$ is proper, lower-semicontinuous, and convex.

The following proposition shows that the gradient step from the explicit Kirszbraun extension admits an alternative representation via the reflected proximal map of a convex piecewise-affine potential, which we now call a convex CPWL potential.

\begin{proposition}[Reflected proximal representation]
\label{prop:reflected-prox-representation}
Let $\Phi$ be defined as in \eqref{eq:phi-gradient}. Then
\[
    I-2\nabla\Phi=2\prox_r-I,
\]
where $r:\R^{n+m}\to\R$ is the convex CPWL
function
\[
r(u,v)=\max_{1\le i\le M}
\left\{
    \frac12\bigl(
        \langle x_i,u\rangle-\langle y_i,v\rangle
    \bigr)
    +\frac18\bigl(
        \|y_i\|^2_2-\|x_i\|^2_2
    \bigr)
\right\}.
\]
\end{proposition}

\begin{proof}
Let $q(z)=\frac12\|z\|^2_2$, and fix $z\in\mathbb{R}^{n+m}$. Recall that, for any
proper lower-semicontinuous convex function $r$,
the Moreau envelope satisfies
\[
\begin{aligned}
(r+q)^*(z)
&=\sup_u\left\{\langle z,u\rangle-r(u)-\frac12\|u\|^2_2\right\}\\
&=\frac12\|z\|^2_2-\inf_u\left\{r(u)+\frac12\|z-u\|^2_2\right\}\\
&=q(z)-\env r(z).
\end{aligned}
\]
Moreover, \cite[Theorem 2.1]{combettes2018monotone} implies that
\[
\nabla \env r = \nabla [q-(r+q)^*] = I-\prox_r,
\]
and consequently $I-2\nabla \env r = 2\prox_r-I$. Thus, we seek a convex function $r$ satisfying $\env r = \Phi$. Let us now go back to the explicit formula $\Phi=q-\frac12g^{**}$. This provides the following characterisation for $r$:
\[
\begin{split}
&\frac12 g^{**} = q-\env r = (r + q)^* \\
&\implies \left(\frac12 g^{**}\right)^*(z) = \frac12 g^{*}(2z)= (r+ q)^{**}(z)=r(z)+q(z)
\end{split}
\]
where we used $(r+q)^{**}=r+q$ by Fenchel--Moreau duality, and $(g^{**})^*=g^*$. This establishes the following candidate for $r$: 
\[
    r(z)=\frac12g^*(2z)-q(z).
\]
We now compute this expression explicitly and verify
that it is convex. Expanding the squares in the definition of $g$ from Theorem~\ref{thm:explicit-kirszbraun}, we obtain
\[
g(u,v)=\|u\|^2_2+\|v\|^2_2+
\min_{1\le i\le M}
\left\{
    -\langle x_i,u\rangle
    +\langle y_i,v\rangle
    +\frac12\|x_i\|^2_2
\right\}.
\]
Its Fenchel conjugate is therefore
\[
\begin{aligned}
g^*(s,t)
&=\sup_{u,v}
\left\{
    \langle s,u\rangle+\langle t,v\rangle-g(u,v)
\right\}\\
&=\max_{1\le i\le M}
\bigg\{
    \sup_u\left(
        \langle s+x_i,u\rangle-\|u\|^2_2
    \right)\\
&\hspace{35mm}
    +\sup_v\left(
        \langle t-y_i,v\rangle-\|v\|^2_2
    \right)
    -\frac12\|x_i\|^2_2
\bigg\}\\
&=\max_{1\le i\le M}
\left\{
    \frac14\|s+x_i\|^2_2
    +\frac14\|t-y_i\|^2_2
    -\frac12\|x_i\|^2_2
\right\},
\end{aligned}
\]
where the last equality follows by evaluating the quadratic suprema.

Consequently,
\[
\begin{aligned}
\frac12g^*(2u,2v)-q(u,v)
&=\max_{1\le i\le M}
\bigg\{
    \frac18\|2u+x_i\|^2_2
    +\frac18\|2v-y_i\|^2_2\\
&\hspace{23mm}
    -\frac14\|x_i\|^2_2
    -\frac12\|u\|^2_2-\frac12\|v\|^2_2
\bigg\}\\
&=\max_{1\le i\le M}
\left\{
    \frac12\bigl(
        \langle x_i,u\rangle-\langle y_i,v\rangle
    \bigr)
    +\frac18\bigl(
        \|y_i\|^2_2-\|x_i\|^2_2
    \bigr)
\right\}\\
&=r(u,v).
\end{aligned}
\]
In particular, $r$ is a finite-valued convex CPWL function and hence is proper and lower-semicontinuous. The preceding identities therefore apply to this choice of $r$, yielding $\Phi=\env r$ and consequently $I-2\nabla\Phi=2\prox_r-I$, as claimed.

\end{proof}

Combining the preceding results, we conclude that the construction of approximate interpolants for finite $1$-Lipschitz-compatible datasets reduces to approximating reflected proximal maps associated with finite-valued convex CPWL functions. In the next section, we establish sufficient conditions under which a class of globally $1$-Lipschitz models can approximate any such map, thereby obtaining a general universality theorem.

\section{Abstract universal approximation theory}
\label{sec:abstract-universality}

In this section, we establish sufficient conditions for a class of globally $1$-Lipschitz maps to be universal among $1$-Lipschitz functions on compact subsets of Euclidean spaces. Our approach is independent of any particular neural network architecture and relies only on a small collection of structural properties. In the next section, we verify these properties for several classes of Lipschitz-constrained neural networks.

\begin{definition}[Abstract model definition]\label{def:abstract-def}
For integers $n,m\geq 1$, let
\[
    \mathcal N(n,m)
    \subseteq \operatorname{Lip}_1(\mathbb R^n;\mathbb R^m)
\]
denote a collection of globally $1$-Lipschitz maps satisfying the following properties in all finite dimensions:
\begin{enumerate}
    \item[\textup{(A1)}] \textbf{Affine nonexpansive maps.}
    For every $A\in\R^{m\times n}$ and $b\in\R^m$, with $\|A\|_2\leq 1$, the affine map $x\mapsto Ax+b$ belongs to $\mathcal N(n,m)$.

    \item[\textup{(A2)}] \textbf{Absolute value.}
    The scalar map $x\mapsto |x|$ belongs to $\mathcal N(1,1)$.

    \item[\textup{(A3)}] \textbf{Composition.}
    If $F\in\mathcal N(n,m)$ and $G\in\mathcal N(m,k)$, then $G\circ F\in\mathcal N(n,k)$.

    \item[\textup{(A4)}] \textbf{Parallel composition.}
    For every $F\in\mathcal N(n,m)$, $G\in\mathcal N(p,q)$, and compact sets $K\subset\R^n$, $L\subset\R^p$, there is a function $H\in\mathcal N(n+p,m+q)$ such that $H(x,y)=(F\oplus G)(x,y):=(F(x),G(y))$ for every $(x,y)\in K \times L$.
\end{enumerate}
\end{definition}

Under assumptions (A1)-(A4), we obtain the following universal approximation result.

\begin{theorem}[Abstract universality theorem]
\label{thm:abstract-universality}
Suppose $(\mathcal N(n,m))_{n,m\geq 1}$ satisfies assumptions \textup{(A1)--(A4)}. Then, for every $n,m\geq 1$, every compact set $K\subset\mathbb R^n$, every $f\in\operatorname{Lip}_1(K;\mathbb R^m)$, and every $\varepsilon>0$, there exists $N\in\mathcal N(n,m)$ such that
\[
    \sup_{x\in K}\|f(x)-N(x)\|_2<\varepsilon.
\]
\end{theorem}

The proof of Theorem~\ref{thm:abstract-universality} builds on the results of Section~\ref{sec:lipschitz-extension}. In particular, Proposition~\ref{prop:finite-interpolation} reduces universality to approximate interpolation of finite $1$-Lipschitz-compatible datasets, while Theorem~\ref{thm:explicit-kirszbraun} and Proposition~\ref{prop:reflected-prox-representation} provide exact interpolants of the form
\[
    \widetilde f=P\circ R_r\circ E,
    \qquad R_r:=2\prox_r-I,
\]
where $r$ is a finite-valued convex CPWL function. Since the affine maps $E$ and $P$ belong to the abstract model class by \textup{(A1)}, it remains to show that reflected proximal maps of this type can be approximated by models satisfying \textup{(A1)--(A4)}. This is the main technical result of the section.

\begin{remark}[Relation to the Restricted Stone--Weierstrass Theorem]
Assumption \textup{(A2)} can be replaced by the stronger condition:
\begin{enumerate}
    \item[\textup{(A2\textquotesingle)}] \textbf{Scalar max/min closure.} If $f,g\in\mathcal N(n,1)$, then $\max\{f,g\}$ and $\min\{f,g\}$ belong to $\mathcal N(n,1)$.
\end{enumerate}
Indeed, \textup{(A1)} and \textup{(A2\textquotesingle)} imply \textup{(A2)}, since
\[
|x|=\max\{x,-x\}.
\]

On the other hand, the Restricted Stone--Weierstrass theorem \cite[Lemma 1]{anil} states that a family of scalar-valued $1$-Lipschitz functions on a compact metric space is dense in the class of all scalar-valued $1$-Lipschitz functions, provided that it is closed under pointwise maximum and minimum (lattice property) and satisfies the two-point interpolation property.

Under \textup{(A1)} and \textup{(A2\textquotesingle)}, both conditions are satisfied: \textup{(A1)} guarantees the two-point interpolation property, while \textup{(A2\textquotesingle)} gives the lattice property.
Consequently, the scalar-valued case ($m=1$) of Theorem~\ref{thm:abstract-universality}, with \textup{(A2)} replaced by \textup{(A2\textquotesingle)}, follows directly from the Restricted Stone--Weierstrass theorem.
Our theorem thus provides an alternative universality principle under different assumptions, which also applies to vector-valued maps where the classical lattice-based argument is not directly applicable.
\end{remark}

\begin{remark}[A weaker assumption on the absolute value]\label{remark:weaker_abs}
For qualitative universal approximation, assumption \textup{(A2)} can be replaced by the weaker condition:
\begin{description}
    \item[\textup{(A2$^*$)} Approximation of the absolute value.] The scalar absolute-value function can be approximated uniformly on compact sets by elements of $\mathcal N(1,1)$.
\end{description}
Indeed, the closure of $\mathcal N$ with respect to uniform convergence on compact sets satisfies \textup{(A2)} by assumption \textup{(A2$^*$)}. Moreover, \textup{(A1)} is inherited by the closure, while \textup{(A3)} and \textup{(A4)} are preserved by locally uniform convergence. Applying the abstract universality theorem to this closure therefore yields universality of the original model class. We retain the stronger assumption \textup{(A2)} to simplify the constructive argument and the derivation of quantitative approximation bounds. We use this weaker assumption to comment on the universality properties of norm-constrained $\mathrm{ReLU}$ networks in Section \ref{sec:network-universality}.
\end{remark}

\begin{theorem}[Approximation of max-affine reflected proximal maps]\label{thm:prox-compiler}
Suppose that $(\mathcal N(n,m))_{n,m\geq 1}$ satisfies assumptions \textup{(A1)--(A4)}. Let $r$ be a convex CPWL function defined as
\begin{equation}\label{eq:cvx_r}
r(u)=\max_{1\le j\le M}(a_j^\top u+b_j),\,\,u\in\R^h,
\end{equation}
and let $\Omega\subset\R^h$ be compact. Then for every $\varepsilon>0$ there exists $N\in\mathcal{N}(h,h)$ such that
\[
 \sup_{\xi\in\Omega}
 \|N(\xi)-R_r(\xi)\|_2\le\varepsilon.
\]
More precisely, we can construct a sequence $\{N_L\}_{L\in\mathbb{N}}\subset \mathcal{N}(h,h)$ satisfying
\begin{equation}\label{eq:rate-main}
 \sup_{\xi\in\Omega}
 \|N_L(\xi)-R_r(\xi)\|_2
 \le \frac{C_\Omega}{\sqrt L}
\end{equation}
for a finite constant $C_\Omega$ independent of $L$.
\end{theorem}

The proof of Theorem~\ref{thm:prox-compiler} consists of
three steps:
\begin{enumerate}
    \item \textbf{Nonexpansive KKT iteration.}
    We reformulate the proximal minimisation problem as a linearly constrained quadratic programme and use its KKT conditions to construct a nonexpansive iterative scheme in an augmented space. We obtain the elementary update by composing an affine reflection with a coordinatewise absolute-value map.

    \item \textbf{Convergence of the iteration.} We show that the Ces\`aro averages of the iterates approximate the reflected proximal map uniformly on compact sets, with an error of order $\mathcal O(L^{-1/2})$.

    \item \textbf{Realisation in the abstract model class.} We show that these averages can be realised exactly by elements of $\mathcal N(h,h)$, using assumptions \textup{(A1)--(A4)}.
\end{enumerate}

\begin{proposition}[Nonexpansive KKT representation]
\label{prop:kkt}
Let
\[
    r(u)=\max_{1\le j\le M}\{a_j^\top u+b_j\},
    \qquad u\in\R^h.
\]
Define $A\in\R^{M\times h}$ with rows $a_j^\top$, and $b=(b_1,\ldots,b_M)^\top$. Set
\[
    C=\begin{bmatrix}A&I_M&-\mathbf 1_M\end{bmatrix}\in\R^{M\times h+M+1},
    \qquad
    \mathcal S=\{z\in\R^{h+M+1}:Cz=-b\},
\]
and consider the map
\begin{equation}\label{eq:functionF}
    F:=T\circ R_{\mathcal S},
    \qquad
    T(u,v,t)=(u,|v|,t-2),\qquad (u,v,t)\in\R^h\times\R^M\times\R,
\end{equation}
where $R_{\mathcal S}$ denotes the reflection across $\mathcal S$, and the absolute value acts coordinatewise on $v\in\R^M$.

Then, $F$ is globally $1$-Lipschitz. Moreover, there exists a map $s_*:\R^h\to\R^{M+1}$ such that, for every $\xi\in\R^h$,
\begin{equation}\label{eq:s_star}
    F(\xi,s_*(\xi))
    =(R_r(\xi),s_*(\xi)).
\end{equation}
\end{proposition}

\begin{proof}
Fix $\xi\in\R^h$. By introducing an epigraph variable $t$, the proximal problem defining $\prox_r$ can be written as the convex quadratic programme
\begin{equation}\label{eq:epigraph-qp}
\begin{aligned}
\min_{u\in\R^h,\ t\in\R}\quad
    &\frac12\|u-\xi\|_2^2+t,\\
\text{subject to}\quad
    &Au+b\le t\mathbf 1_M.
\end{aligned}
\end{equation}
Its Lagrangian is
\[
    \mathcal L(u,t,\lambda)
    =\frac12\|u-\xi\|_2^2+t
    +\lambda^\top(Au+b-t\mathbf 1_M),
\]
where $\lambda\in\R^M_{\ge 0}$ is the vector of Lagrange multipliers. Since the constraints are strictly feasible, the KKT conditions characterise optimality (see, e.g.,~\cite[Section~5.5.3]{boyd2004convex}).

Let $u=\prox_r(\xi)$ and $t=r(u)$. Stationarity with respect to $u$ and $t$ gives
\[
    u-\xi+A^\top\lambda=0,
    \qquad
    1-\mathbf 1_M^\top\lambda=0.
\]
Introducing the nonnegative slack variable
\[
    v=t\mathbf 1_M-Au-b\ge0,
\]
the complementary slackness conditions become
$\lambda_jv_j=0$ for every $j$. Thus, the KKT conditions yield
\begin{equation}\label{eq:KKT}
    A^\top\lambda=\xi-u,\qquad
    \lambda\ge0,\qquad
    \mathbf 1_M^\top\lambda=1,\qquad
    \lambda_jv_j=0.
\end{equation}

We now use these conditions to establish the claimed fixed-state representation. First, the point $p:=(u,v,t)$ belongs to $\mathcal S$, since
\[    Au+v-t\mathbf 1_M=-b.\]
Moreover,
\[
    C^\top\lambda    =
    \begin{pmatrix}
        A^\top\lambda\\
       \lambda\\
        -\mathbf 1_M^\top\lambda
    \end{pmatrix}
    =
    \begin{pmatrix}
        \xi-u\\
        \lambda\\
        -1
    \end{pmatrix}.
\]
Since $C^\top\lambda$ is normal to $\mathcal S$,
the orthogonal projection of $p+C^\top\lambda$
onto $\mathcal S$ is precisely $p$.
Consequently, reflection across $\mathcal S$ gives
\[
    R_{\mathcal S}(p+C^\top\lambda)
    =p-C^\top\lambda.
\]
Substituting the expressions above, we obtain
\[
    R_{\mathcal S}(\xi,v+\lambda,t-1)
    =(2u-\xi,v-\lambda,t+1).
\]

By complementary slackness, $v,\lambda\ge0$ and $v_j\lambda_j=0$, so
\[
    |v-\lambda|=v+\lambda.
\]
Applying $T$ therefore yields
\[
\begin{aligned}
   F(\xi,v+\lambda,t-1)
    &=T(2u-\xi,v-\lambda,t+1)\\
   &=(2u-\xi,v+\lambda,t-1).
\end{aligned}
\]
Since $2u-\xi=R_r(\xi)$, the desired identity
follows by setting
\[
    s_*(\xi)=(v+\lambda,t-1).
\]
Although the KKT multiplier $\lambda$ need not be unique, any admissible choice defines a state satisfying the required identity.

Since $R_{\mathcal S}$ is the reflection across an affine subspace, it is an isometry. Moreover, $T$ is nonexpansive, and hence so is $F=T\circ R_{\mathcal{S}}$.
\end{proof}

\begin{proposition}\label{prop:cesaro}
Define the function $F:\R^{h+M+1}\to\R^{h+M+1}$ as in \eqref{eq:functionF}, and, for a fixed $\xi\in\R^h$ and $s_0=0_{M+1}\in\R^{M+1}$, consider the iteration
\[
(y_k,s_{k+1})=F(\xi, s_k),\quad k\geq 0.
\]
Then, for every $L\in\mathbb{N}$, the Cesàro average
\[
\widehat{y}_L(\xi):=\frac{1}{L}\sum_{k=0}^{L-1}y_k
\]
satisfies
\[
\|\widehat{y}_L(\xi)-R_r(\xi)\|_2 \leq \frac{\|s_*(\xi)\|_2}{\sqrt{L}},
\]
with $s_*(\xi)$ defined as in \eqref{eq:s_star}.
\end{proposition}
\begin{proof}
For every $k\geq 0$, we have
\begin{equation}\label{eq:fejer-one-step}
 \|s_k-s_*(\xi)\|^2_2\ge \|F(\xi,s_k) - F(\xi,s_*(\xi))\|^2_2 = 
 \|y_k-R_r(\xi)\|^2_2
 +\|s_{k+1}-s_*(\xi)\|^2_2.
\end{equation}
Consequently,
\begin{equation}\label{eq:square-summable}
 \sum_{k=0}^{L-1}\|y_k-R_r(\xi)\|^2_2
 \le
 \|s_0-s_*(\xi)\|^2_2
 =\|s_*(\xi)\|^2_2.
\end{equation}
By Jensen's inequality for the squared norm, we obtain
\[
 \|\widehat y_L(\xi)-R_r(\xi)\|^2_2\le \frac1L\sum_{k=0}^{L-1}\|y_k-R_r(\xi)\|^2_2\le \frac{\|s_*(\xi)\|^2_2}{L}.
\]
Hence
\begin{equation}\label{eq:pointwise-rate}
 \|\widehat y_L(\xi)-R_r(\xi)\|_2
 \le \frac{\|s_*(\xi)\|_2}{\sqrt L}.
\end{equation}
\end{proof}

\begin{lemma}
Let $\Omega\subset\R^h$ be compact. Then there is $C_\Omega>0$ such that
\[
\sup_{\xi\in\Omega} \|s_*(\xi)\|_2\leq C_{\Omega},
\]
where $s_*(\xi)$ is characterised as in \eqref{eq:s_star}.
\end{lemma}
\begin{proof}
The map $u(\xi)=\prox_r(\xi)$ is $1$-Lipschitz, hence in particular continuous. Thus $u(\Omega)$ is compact. Since $r$ is finite-valued and continuous, $t(\xi)=r(u(\xi))$ is bounded on $\Omega$. The slack
\[
 v(\xi)=t(\xi)\mathbf 1_M-Au(\xi)-b
\]
is therefore bounded. Finally, every KKT multiplier satisfies $\lambda\ge0$ and $\mathbf 1_M^\top\lambda=1$, so
\[
 \|\lambda\|_2\le\|\lambda\|_1=1.
\]
Thus there exists $C_\Omega<\infty$ such that a KKT state can be selected with
\begin{equation}\label{eq:uniform-state-bound}
 \|s_*(\xi)\|_2\le C_\Omega
 \qquad(\xi\in\Omega).
\end{equation}
\end{proof}

It remains to show that the Ces\`aro averages
$\widehat y_L$ can be realised by elements of the
abstract model class.

\begin{proposition}[Realisation of the Ces\`aro averages]
\label{prop:cesaro-realization}
Let $F$ be defined by \eqref{eq:functionF}, and
consider the recurrence $(y_k,s_{k+1})=F(\xi,s_k)$, with $s_0=0$. Under assumptions \textup{(A1)--(A4)}, for every
$L\ge1$ and $K\subset\R^h$ compact, there exists $H\in\mathcal{N}(h,h)$ such that $H(\xi)=\widehat{y}_L(\xi)$ for every $\xi\in K$, where
\[
    \widehat y_L(\xi)=
    \frac1L\sum_{k=0}^{L-1}y_k.
\]
\end{proposition}

\begin{proof}
The recurrence repeatedly uses the same input $\xi$. To realise it through nonexpansive compositions, set $c=L^{-1/2}$ and define
\begin{equation}\label{eq:normalized-lift}
    E_L(\xi)
    =(c\xi,\ldots,c\xi,0)
    \in\R^{Lh+M+1},
\end{equation}
where the last $M+1$ coordinates represent the initial state $s_0=0$. Since $Lc^2=1$, the map $E_L$ is a linear isometry and hence belongs to $\mathcal N(h,Lh+M+1)$ by \textup{(A1)}.

Next, define the rescaled update
\begin{equation}\label{eq:F-scaled}
    F_c(w)=cF(w/c),
\end{equation}
so that $F_c(c\xi,cs_k)=cF(\xi,s_k)=(cy_k,cs_{k+1})$. Writing
\[
    R_{\mathcal S}(w)=Ow+d,
\]
where $O$ is orthogonal, we have
\[
    cR_{\mathcal S}(w/c)=Ow+cd.
\]
Moreover, since $T(u,v,t)=(u,|v|,t-2)$, its rescaling is
\[
    T_c(u,v,t):=cT(u/c,v/c,t/c)
    =(u,|v|,t-2c).
\]
Consequently,
\[
    F_c=T_c\circ R_{\mathcal S,c},
    \qquad
    R_{\mathcal S,c}(w)=Ow+cd.
\]
The map $R_{\mathcal S,c}$ is an affine isometry, while $T_c$ consists of coordinatewise absolute values and a translation.  We now work in the lifted space
\[
    \mathcal H_L=(\R^h)^L\times\R^{M+1}.
\]
For $k=0,\ldots,L-1$, define $U_{k,c}$ as the map that applies $F_c$ to the $(k+1)$-st input and the shared auxiliary state stored in the last $M+1$ components, fixing all the other components.

By the explicit decomposition of $F_c$, each $U_{k,c}$ can be written as
\[
    U_{k,c}=\mathcal T_{k,c}\circ\mathcal R_{k,c},
\]
where $\mathcal R_{k,c}$ is an affine isometry and $\mathcal T_{k,c}$ applies absolute values to selected coordinates, preserves the others, and performs a translation.

Let
\[
    K_0=E_L(K),\qquad
    K_{k+1}=U_{k,c}(K_k),
    \quad k=0,\ldots,L-1.
\]
Since $K$ is compact and all the maps involved are continuous, each $K_k$ is compact.

For every $k$, the set $\mathcal R_{k,c}(K_k)$ is compact. By repeated application of \textup{(A1)--(A4)}, there exists a map $V_{k,c}\in\mathcal N(Lh+M+1,Lh+M+1)$ agreeing with $\mathcal T_{k,c}$ on this set. Consequently,
\[
    \widetilde U_{k,c}
    :=V_{k,c}\circ\mathcal R_{k,c}
    \in\mathcal N(Lh+M+1,Lh+M+1)
\]
by \textup{(A1)} and \textup{(A3)}, and
\[
    \widetilde U_{k,c}|_{K_k}
    =U_{k,c}|_{K_k}.
\]
It follows inductively that, for every
$\xi\in K$,
\[
    (\widetilde U_{L-1,c}\circ\cdots
    \circ\widetilde U_{0,c}\circ E_L)(\xi)
    =(cy_0,\ldots,cy_{L-1},cs_L),
\]
with $\widetilde U_{L-1,c}\circ\cdots
    \circ\widetilde U_{0,c}\circ E_L\in\mathcal{N}(h,Lh+M+1)$. Finally, define the linear readout
\begin{equation}\label{eq:average-readout}
    Q_L(w_0,\ldots,w_{L-1},s)
    =c\sum_{k=0}^{L-1}w_k.
\end{equation}
Its operator norm is $\|Q_L\|_2=c\sqrt L=1$, so $Q_L\in\mathcal N(Lh+M+1,h)$ by \textup{(A1)}.

Therefore, the map
\[
    H=Q_L\circ\widetilde U_{L-1,c}
    \circ\cdots\circ\widetilde U_{0,c}
    \circ E_L
\]
belongs to $\mathcal N(h,h)$ by
\textup{(A3)}. Moreover, for every $\xi\in K$,
\[
H(\xi)=Q_L(cy_0,\ldots,cy_{L-1},cs_L)=c^2\sum_{k=0}^{L-1}y_k=\widehat y_L(\xi).
\]
This concludes the proof.
\end{proof}

Combining Proposition~\ref{prop:cesaro-realization} with the preceding convergence estimate and the uniform boundedness of the auxiliary states, we obtain, for every compact $\Omega\subset\R^h$ and every $L\ge1$, a map $H_{L,\Omega}\in\mathcal N(h,h)$ such that
\[
    \sup_{\xi\in\Omega}
    \|H_{L,\Omega}(\xi)-R_r(\xi)\|_2
    \le \frac{C_\Omega}{\sqrt L}.
\]
This completes the proof of Theorem~\ref{thm:prox-compiler}.

Theorem~\ref{thm:abstract-universality} now follows by combining the preceding results. Indeed, Proposition~\ref{prop:reflected-prox-representation} provides an exact interpolant of any finite $1$-Lipschitz-compatible dataset in the form $P\circ R_r\circ E$. By Theorem~\ref{thm:prox-compiler} and assumptions (A1) and (A3), this interpolant can be approximated arbitrarily well on the dataset by an element of $\mathcal N(n,m)$. The finite-data interpolation criterion of Proposition~\ref{prop:finite-interpolation} then establishes the desired universal approximation property.

\section{Universal 1-Lipschitz neural networks}\label{sec:network-universality}

In the previous section, we established that any family of globally $1$-Lipschitz maps satisfying assumptions \textup{(A1)--(A4)} of Definition~\ref{def:abstract-def} is dense in $\mathrm{Lip}_1(K;\R^m)$, for every compact set $K\subset\R^n$. We now apply this abstract result to four families of $1$-Lipschitz neural network architectures, obtaining their universality. We allow these networks to have arbitrary finite width and depth.

The first family, which we denote by $\mathcal R(n,m)$, consists of $1$-Lipschitz residual networks obtained by alternating affine nonexpansive maps with residual blocks of the form
\[
\Psi(x)=x-W^\top\operatorname{ReLU}(Wx+b), \qquad \|W\|_2^2\leq 2.
\]
More precisely, the networks take the form
\[
N=A_L\circ\Psi_{L-1}\circ A_{L-1}\circ\cdots\circ\Psi_1\circ A_1,
\]
where $L\geq 1$, the $A_\ell$ are affine nonexpansive maps, possibly changing the dimension, and each $\Psi_\ell$ acts on a fixed-dimensional Euclidean space. Both affine maps and residual blocks can exactly represent the identity, so this formulation also includes arbitrary finite compositions of these operations. In particular, it includes the standard architecture
\[
N=P\circ\Psi_J\circ\cdots\circ\Psi_1\circ E,
\]
where $E:\R^n\to\R^h$ and $P:\R^h\to\R^m$ are $1$-Lipschitz affine lifting and projection layers, and $h$ and $J$ are arbitrary. This architecture is considered in~\cite{sherry,murari2025approximation,meunier22a,brauLip}.

The remaining three families are \emph{spectrally constrained feedforward networks} of the form
\[
    N=A_L\circ\sigma_{L-1}\circ A_{L-1}
    \circ\cdots\circ\sigma_1\circ A_1,
\]
where $A_\ell(x)=W_\ell x+b_\ell$, with $\|W_\ell\|_2\le1$, and each activation $\sigma_1,\dots,\sigma_{L-1}$ is globally $1$-Lipschitz. We allow arbitrary intermediate dimensions and the affine-only case $L=1$. The three families differ in their admissible activations. $\mathcal G(n,m)$ consists of \emph{GroupSort networks with group size $2$} \cite{anil}, also known as \emph{MaxMin networks}, where the activation acts on disjoint pairs of coordinates according to
\[
    \operatorname{MaxMin}(x_1,x_2)
    =
    \bigl(\max\{x_1,x_2\},\min\{x_1,x_2\}\bigr).
\]
$\mathcal{P}(n,m)$ consists of \emph{deep spline networks} \cite{neumayer}, where activations act coordinatewise through learnable continuous piecewise affine functions with slopes of absolute value at most one. The coordinatewise activations are independently parametrised as linear splines of the form
\[
\sigma_{\ell,j}(t)=b_{1,j}^\ell+b_{2,j}^\ell t+
\sum_{k=1}^{K_j^\ell}a_{k,j}^\ell\operatorname{ReLU}(t-\tau_{k,j}^\ell).
\]
The coefficients and knots are learnable and chosen independently for each neuron, with the $1$-Lipschitz constraint enforced by requiring that the slopes of all affine pieces have absolute value at most one. Finally, $\mathcal A(n,m)$ consists of \emph{absolute-value feedforward networks} \cite{massucco}, where every hidden activation is the coordinatewise map $x\mapsto |x|$.

\begin{corollary}[Universality of $1$-Lipschitz networks]
\label{cor:network-universality}
Let $\mathcal C\in\{\mathcal R,\mathcal G,\mathcal{P},\mathcal A\}$. For every $n,m\ge1$, compact $K\subset\R^n$, $f\in\mathrm{Lip}_1(K;\R^m)$, and $\varepsilon>0$, there exists $N\in\mathcal C(n,m)$ such that
\[
    \sup_{x\in K}\|N(x)-f(x)\|_2<\varepsilon.
\]
\end{corollary}

\begin{proof}
We divide the proof into substeps.
\paragraph{Affine maps and composition.} By construction, all four classes contain every affine map $x\mapsto Wx+b$ with $\|W\|_2\le1$, establishing \textup{(A1)}. Composing two admissible networks yields another admissible network, after merging consecutive affine transformations if necessary. This establishes \textup{(A3)}.

\paragraph{Absolute-value representation.} For $\mathcal A$ and $\mathcal{P}$, assumption \textup{(A2)} holds immediately, since the scalar absolute value is an admissible activation. For $\mathcal R$, observe that
\[
    x-\sqrt{2}\mathrm{ReLU}(\sqrt{2}x)=x-2\mathrm{ReLU}(x)=-|x|,
\]
so $|\cdot|$ is obtained from an admissible residual block followed by multiplication by $-1$. For $\mathcal G$, we have
\[
    |x|=
    \frac1{\sqrt2}
    \begin{pmatrix}1&-1\end{pmatrix}
    \operatorname{MaxMin}
    \left(
        \frac1{\sqrt2}
        \begin{pmatrix}x\\-x\end{pmatrix}
    \right).
\]
Both affine transformations have operator norm one, establishing \textup{(A2)} for all four classes.

\paragraph{Parallel composition for residual, GroupSort, and spline networks.} To concatenate two neural networks in parallel, we first ensure that they have the same number of nonlinear layers. This is achieved by padding the shallower network with identity layers. Then, we need to show that we can recover the same input-output transformation on arbitrary compact sets by properly choosing the network weights.

For $\mathcal R$, identity residual blocks are obtained by setting the weight matrix to zero, while parallel residual blocks can be represented with block-diagonal weights. For $\mathcal{P}$, the identity is an admissible spline activation, and independently chosen coordinatewise activations allow block-diagonal parallelisation.

For $\mathcal G$, consider the isometric embedding defined by the matrix
\[
    D_m=\frac{1}{\sqrt{2}}(I_m\otimes 1_2)\in\R^{2m\times m},
\]
so that
\[
    D_mx=\frac{1}{\sqrt{2}}(x_1,x_1,\ldots,x_m,x_m)^\top.
\]
Since MaxMin preserves pairs of equal entries and $D_m^\top D_m = I_m$, we recover
\[
    D_m^\top\operatorname{MaxMin}(D_mx)=x.
\]
Both $D_m$ and $D_m^\top$ have operator norm one. Hence identity maps can be represented through a MaxMin activation. Networks of equal depth can then be parallelised using block-diagonal affine transformations and independent sorting of coordinate pairs. Consequently, $\mathcal R$, $\mathcal G$, and $\mathcal{P}$ satisfy even the global version of \textup{(A4)}.

\paragraph{Local parallel composition for absolute-value networks.} Finally, consider $\mathcal A$. Since the absolute-value activation does not preserve negative inputs, we realise the identity map on compact sets through a suitable translation. For any nonempty compact set $K\subset\R^m$, we can choose $B:=\max_{x\in K}\|x\|_2\geq 0$ so that
\[
    J_B(x):=|x+B\mathbf1_m|-B\mathbf1_m=x,
    \qquad x\in K.
\]
The map $J_B$ is represented by a spectrally constrained feedforward network with one absolute-value activation. Hence, given two networks of different depths, we can pad the shallower one with such maps, chosen to act as the identity on the compact set of relevant outputs. The resulting networks have equal depth and can be parallelised through block-diagonal affine transformations. Their parallel composition agrees exactly with the desired map on the prescribed compact product domain, establishing the local assumption \textup{(A4)}.

The conclusion follows from Theorem~\ref{thm:abstract-universality}.
\end{proof}

\begin{corollary}[Universality of spectrally constrained ReLU networks]\label{corollary:relu}
Let $\mathcal F(n,m)$ denote the family of feedforward $\mathrm{ReLU}$ networks with arbitrary finite width and depth, whose affine layers satisfy the spectral norm constraint $\|W\|_2\leq 1$. Then, for every compact set $K\subset\mathbb R^n$, every $f\in\operatorname{Lip}_1(K;\mathbb R^m)$, and every $\varepsilon>0$, there exists $N\in\mathcal F(n,m)$ such that
\[
\sup_{x\in K}\|N(x)-f(x)\|_2<\varepsilon.
\]
\end{corollary}
\begin{proof}
The class satisfies \textup{(A1)} and \textup{(A3)} by construction. Assumption \textup{(A4)} follows from local identity padding, since ReLU acts as the identity on nonnegative inputs. Moreover, Appendix~\ref{appendix:relu_abs} establishes \textup{(A2$^*$)} by constructing spectrally constrained ReLU networks that approximate the absolute value uniformly on compact sets. The result therefore follows from Remark~\ref{remark:weaker_abs}.
\end{proof}
We do not include this architecture in the quantitative analysis of Theorem~\ref{thm:quantitative}, which relies on exact representations of the absolute value. For ReLU networks, the additional approximation introduces an error that must be accounted for in the network complexity bounds.

The same qualitative universality result was recently established by Goujon~\cite{goujon2026universalitycertifiably1lipschitzrelu} through a different construction based on compositions of proximal maps.

\begin{remark}[Complexity of the architectural realisations]\label{remark:O_scaling}
The constructions in this section let us derive the asymptotic width and depth bounds for all four architectures directly from the abstract construction in Proposition~\ref{prop:cesaro-realization}. Indeed, each elementary operation required by that construction, namely an affine nonexpansive map followed by coordinatewise absolute values on selected coordinates, can be realised by each architecture using $\mathcal{O}(1)$ layers and width $\mathcal{O}(H)$, where $H$ is the dimension of the ambient space. The implicit constants are independent of $H$ and may depend on the architecture. Consequently, the concrete network realisations preserve the asymptotic growth of the lifted dimension and the number of sequential updates in Proposition~\ref{prop:cesaro-realization}. This allows us to establish common width and depth bounds for all four architectures in Theorem~\ref{thm:quantitative}.
\end{remark}

\section{Approximation rates and discussion}\label{sec:limitations-and-rates}
The proof of Theorem \ref{thm:abstract-universality} is constructive but does not aim at optimally-sized networks. It combines finite interpolation through a reflected proximal map with a nonexpansive iterative approximation of that map. We now quantify the resulting error and network size before discussing potential improvements.

\subsection{Quantitative approximation bounds}
This section derives the explicit dependence of Theorem \ref{thm:prox-compiler} on the interpolation dataset. We call \textit{network width} the largest number of neurons appearing in one of the layers.

\begin{theorem}[Quantitative approximation bounds by $1$-Lipschitz networks]\label{thm:quantitative}
Fix $n,m\in\mathbb{N}$, and consider $\mathcal C\in\{\mathcal R,\mathcal G,\mathcal{P},\mathcal A\}$. Let $K\subset\mathbb{R}^n$ be nonempty and compact, with $K\subseteq B_R(0)$, $R>0$, and let $f\in\mathrm{Lip}_1(K;\R^m)$ satisfy $\sup_{x\in K}\|f(x)\|_2\le B$. Set
\[
D = \sqrt{R^2+B^2},\quad U=R+\frac{D}{2},\quad T=\frac{D^2}{8}+\frac{DU}{2},\quad C(R,B)=3T+2.
\]
For every $\rho>0$ and integer $L\ge 1$, there exists $N_{L,\rho}\in\mathcal{C}(n,m)$ such that
\begin{equation}\label{eq:explicit_bound}
\sup_{x\in K}\|N_{L,\rho}(x)-f(x)\|_2\le 2\rho + \frac{C(R,B)}{\sqrt L}\left(1+\frac{2R}{\rho}\right)^{n/2}.
\end{equation}
Moreover, the network can be chosen with
\[
\mathrm{width}(N_{L,\rho}) = \mathcal{O}\left( L(n+m)+\left(1+\frac{2R}{\rho}\right)^n\right),\quad \mathrm{depth}(N_{L,\rho}) = \mathcal{O}(L).
\]
\end{theorem}
Note that the bound on $f$ is not an additional assumption, since $f$ is continuous and $K$ is compact, and hence such a constant $B$ always exists.
\begin{proof}
Theorem~\ref{thm:abstract-universality} already guarantees the existence of a network $N_{L,\rho}$ satisfying \eqref{eq:explicit_bound}. Here, we make the construction explicit to quantify the dependence of the network width and depth on $L$ and $\rho$. By a standard covering argument, see \cite[Proposition 4.2.10]{Vershynin_2026}, there exists a $\rho$-net $\{x_1,\dots,x_M\}\subset K$ with
\[
M\le \left(1+\frac{2R}{\rho}\right)^n,
\]
which implies that $M=\mathcal{O}\left((1+2R/\rho)^n\right)$. Put $y_i=f(x_i)$ and let $r:\mathbb{R}^{n+m}\to\mathbb{R}$ be as in \eqref{eq:cvx_r}, i.e.,
\[
r(z)= \max_{1\le i\le M}(a_i^\top z + b_i),\quad a_i=\frac12(x_i,-y_i),\quad b_i=\frac18(\|y_i\|_2^2-\|x_i\|_2^2).
\]
This implies that $P\circ R_r\circ E(x_i)=y_i$, and, by nonexpansiveness, we also have
\[
\sup_{x\in K}\|P\circ R_r\circ E(x)-f(x)\|_2\le 2\rho.
\] 
Recall that since $E$ and $P$ are admissible maps in $\mathcal{C}$, the only other approximation occurring in the constructive proof is the one for $R_r$, which satisfies
\[
\|\widehat{y}_L(\xi)-R_r(\xi)\|_2\le \frac{\|s_*(\xi)\|_2}{\sqrt L},
\]
where $\xi=E(x)=(x,0)$, and
\[
s_*(\xi)=(v+\lambda,t-1),\quad \mathbf{1}_M^\top \lambda=1,\quad t=r(u),\quad u=\prox_r(\xi).
\]
Since $\|x_i\|_2\le R$ and $\|y_i\|_2=\|f(x_i)\|_2\le B$, we recover
\[
\|a_i\|_2\le \frac12\sqrt{R^2+B^2}=\frac{D}{2}.
\]
Similarly, 
\[
|b_i|=\frac18 \left|\|y_i\|_2^2-\|x_i\|^2_2\right|\le \frac18 (\|y_i\|_2^2+\|x_i\|^2_2)\le \frac{D^2}{8}.
\]
By optimality, we know that $\xi-u\in\partial r(u)$. Moreover, since $\partial r(u)\subseteq \mathrm{conv}\{a_i\,\mid\,i=1,\dots,M\}$, it follows that
\[
\frac{D}{2}\ge \|\xi-u\|_2 \ge \|u\|_2-\|\xi\|_2\implies \|u\|_2\leq \frac{D}{2} + R=U. 
\]
We also have $|t|=|r(u)|\le DU/2+D^2/8=T$, and $1=\|\lambda\|_1\ge \|\lambda\|_2$. Moreover, recalling that $v = t\mathbf 1_M -Au-b$, we also derive that
\[
\|v\|_2\le \sqrt{M} (T + DU/2 + D^2/8)=2T\sqrt{M}.
\]
Therefore, 
\[
\begin{split}
\|s_*(\xi)\|_2 &\le \|v+\lambda\|_2 + |t-1| \leq \|v\|_2 + \|\lambda\|_2 + |t| + 1 \leq 2+2T\sqrt{M} + T\\
&\le \sqrt{M}(2+2T+T)= (3T+2)\sqrt{M} = C(R,B)\sqrt{M}.
\end{split}
\]
By Proposition~\ref{prop:cesaro-realization}, applied with $h=n+m$ and $\Omega=E(K)$, there exists a map $H_{L,\rho}\in\mathcal C(n+m,n+m)$ satisfying
\[
H_{L,\rho}(\xi)=\widehat y_L(\xi),
\qquad \xi\in E(K).
\]
Since $E$ and $P$ are affine nonexpansive maps and $\mathcal C$ is closed under composition, the network
\[
N_{L,\rho}:=P\circ H_{L,\rho}\circ E
\]
belongs to $\mathcal C(n,m)$. Consequently, by the nonexpansiveness of $P$, for every $x\in K$,
\[
\begin{aligned}
    \|N_{L,\rho}(x)-f(x)\|_2
    &\leq \|P\circ H_{L,\rho}\circ E(x)-P\circ R_r\circ E(x)\|_2+\|P\circ R_r\circ E(x)-f(x)\|_2\\
    &\leq \|H_{L,\rho}(E(x))-R_r(E(x))\|_2+2\rho.
\end{aligned}
\]
Taking the supremum over $K$ and combining the previous estimates, we obtain
\begin{equation}\label{eq:bound_rho}
\begin{aligned}
\sup_{x\in K}\|N_{L,\rho}(x)-f(x)\|_2\leq 2\rho+C(R,B)\frac{\sqrt M}{\sqrt L}\leq 2\rho+\frac{C(R,B)}{\sqrt L}
\left(1+\frac{2R}{\rho}\right)^{n/2},
\end{aligned}
\end{equation}
as desired. Finally, the construction of Proposition~\ref{prop:cesaro-realization} involves $L$ sequential updates in a lifted space of dimension $H=L(n+m)+M+1$. By Remark~\ref{remark:O_scaling}, the four architectures realise these updates with constant overhead in depth and width. Hence,
\[
\mathrm{width}(N_{L,\rho})=\mathcal O(H),
\qquad
\mathrm{depth}(N_{L,\rho})=\mathcal O(L),
\]
which, together with the covering estimate for $M$, gives the claimed bounds.
\end{proof}
It is thus immediate to see that picking $\rho=\varepsilon/4$ and the integer $L$ satisfying
\[
L \ge \frac{4C^2(R,B)}{\varepsilon^{n+2}}(\varepsilon + 8R)^n,
\]
one recovers an approximation error of at most $\varepsilon$, see \eqref{eq:bound_rho}. This can be achieved with a network having width and depth of the order of $\varepsilon^{-(n+2)}$. We note that these estimates follow from our constructive proof and are likely not optimal.

\subsection{Limitations of the construction}

The quantitative bounds established above reflect several sources of inefficiency in our construction. First, the use of generic covering arguments does not exploit the geometry or regularity of the target function, and may require a number of interpolation points growing as $\mathcal O(\rho^{-n})$, even when substantially smaller interpolation sets could suffice. Second, the approximation of the reflected proximal map through Ces\`aro averages converges at a rate $\mathcal O(L^{-1/2})$, while the lifted-input construction to recover such averages requires an auxiliary dimension increasing with both the number of interpolation points $M$ and the number of iterations $L$. Consequently, the resulting width and depth estimates should not be interpreted as optimal approximation rates.

A further limitation concerns the generality of the architectural assumptions. Conditions \textup{(A1)--(A4)} are sufficient, but not necessary, for universal approximation, and require the exact realisation of certain elementary operations. Furthermore, all the architectures considered in Section~\ref{sec:network-universality} enforce nonexpansiveness at the level of individual layers or blocks, which is a stronger requirement than global nonexpansiveness of the resulting network. Relaxing these restrictions could allow more efficient representations at finite width and depth, while still preserving the global $1$-Lipschitz constraint.

\subsection{Extensions}

We discuss four possible directions for improving the efficiency of our construction: selecting interpolation nodes based on the structure of the target function, considering alternative convex potentials, using compositions of reflected proximal maps, and developing more efficient approximations of these maps. All these directions remain within the interpolation-based framework underlying our universality proof. The reliance on interpolation may itself be inefficient, and developing an alternative approximation strategy that preserves the Euclidean $1$-Lipschitz constraint remains an open direction.

\subsubsection{Choice of interpolation nodes}

Consider the function $f(x)=|x|$ defined over $\mathbb R$. Instead of picking $M$ interpolation nodes generating a $\rho$-net of $[-R,R]\subset \mathbb R$, $R>0$, we can leverage the geometry of the function $f$ and choose them more efficiently. Here, the three nodes $x_1=-R$, $x_2=0$, and $x_3=R$, are sufficient to exactly represent $f$ with a $1$-Lipschitz interpolant. This observation follows from a rigidity property of $1$-Lipschitz interpolants. Let $g$ be a $1$-Lipschitz interpolant at $x,y\in\mathbb R$ of $f$, $x<y$, and assume that \begin{equation}\label{eq:dist_preserve} |f(x)-f(y)|=|x-y|.\end{equation} Set $z=(1-t)x+ty$, $t\in [0,1]$. We then see that
\[
\begin{split}
|g(x)-g(y)|&=|g(x)-g(z)+g(z)-g(y)|\\
&\le |g(x)-g(z)|+|g(z)-g(y)|\le |x-z|+|y-z|\\
&=|x-y|=|g(x)-g(y)|.
\end{split}
\]
Therefore, all the inequalities are equalities, and hence $g(z)=(1-t)f(x)+tf(y)$. This means that, under assumption \eqref{eq:dist_preserve}, if $f|_{[x,y]}$ is linear, $g$ coincides with $f$ over the whole of $[x,y]$. For $f(x)=|x|$, the conditions above are satisfied over $[x_1,x_2]$ and $[x_2,x_3]$, and hence any $1$-Lipschitz interpolant of $f$ over $x_1,x_2,x_3$ represents $f$ over the whole of $[-R,R]$. This or similar mechanisms could allow us to reduce the value of $M$ depending on the geometry and regularity of the target function class, hence improving the efficiency of our construction.

\subsubsection{Extension of the convex potential family}
Another possibility for improving the efficiency of our construction is to consider alternative convex potentials whose reflected proximal maps admit simpler neural network representations. As an elementary example, consider $f(x)=|x|$ and the convex cone
\[
C=\{(q,p)\in\mathbb R^2:p\geq |q|\}.
\]
Taking $r=\iota_C$, the indicator function of $C$, gives $\prox_r=P_C$, the orthogonal projection onto $C$. We remark that $r$ is a proper, lower-semicontinuous, polyhedral convex function, and takes values in the extended real line $\mathbb R\cup \{+\infty\}$. Since $P_C(x,0)=\left(\frac{x}{2},\frac{|x|}{2}\right)$, we obtain the exact representation
\[
f=P\circ(2P_C-I)\circ E,
\]
where $E(x)=(x,0)$ and $P(q,p)=p$. Moreover, the reflected projection $2P_C-I$ can be realised by a single admissible residual block,
\[
2P_C-I=I-\sqrt{2}W^\top\operatorname{ReLU}(\sqrt{2}W\cdot),
\]
with $W=-O$, where $O$ denotes the clockwise rotation by $45^\circ$. This example suggests investigating broader classes of convex potentials whose reflected proximal maps admit exact or more efficient neural network realisations, potentially improving the complexity of the proposed construction.

\subsubsection{Composition of reflected proximal maps}

The construction underlying our abstract universality theorem represents a $1$-Lipschitz interpolant through a single reflected proximal map. An alternative is to seek factorisations through compositions of simpler reflected proximal maps of the form
\[
f\approx P\circ R_{r_J}\circ\cdots\circ R_{r_1}\circ E.
\]
Recall that
\[
R_r=\nabla\left(\frac12\|\cdot\|_2^2-2\operatorname{env}r\right),
\]
so the Jacobian of $R_r$ is symmetric almost everywhere. In contrast, compositions of reflected proximal maps need not retain this property and therefore need not themselves be reflected proximal maps. This suggests that compositions may provide more flexible factorisations in the lifted space, potentially allowing complex nonexpansive maps to be represented through simpler maps. Whether such factorisations can yield smaller networks or improved quantitative approximation bounds remains an open question.

A related approach was recently proposed by Goujon~\cite{goujon2026universalitycertifiably1lipschitzrelu}, who constructs approximate interpolants of finite $1$-Lipschitz datasets through compositions of proximal maps in a lifted space. Although these are ordinary rather than reflected proximal maps, the construction provides further motivation for investigating such factorisations.

\subsubsection{More efficient approximations of reflected proximal maps}

Our construction approximates reflected proximal maps through Ces\`aro averages of a nonexpansive KKT iteration, yielding a convergence rate of $\mathcal{O}(L^{-1/2})$. Moreover, the corresponding network realisation requires $L$ copies of the input, resulting in a lifted dimension that grows linearly with the number of iterations. An additional potential source of inefficiency is that the construction relies exclusively on elementary operations, namely affine transformations and coordinatewise absolute values. While these operations are sufficient to establish universality under minimal architectural assumptions, they do not necessarily provide the most efficient representation of the target maps. In particular, exploiting richer nonlinearities or more general nonexpansive maps available in specific architectures could yield substantially more efficient approximations. It would therefore be interesting to investigate alternative iterative schemes with faster convergence rates, as well as constructions that reduce the required lifted dimension or exploit more expressive elementary operations while preserving global nonexpansiveness.

\section{Conclusions}\label{sec:conclusions}

We have established a universal approximation theorem for vector-valued $1$-Lipschitz functions between finite-dimensional Euclidean spaces. Our approach identifies sufficient structural conditions for a family of nonexpansive models to be universal and verifies these conditions for four specific classes of neural network architectures.  The weaker condition on absolute-value approximation also provides an alternative proof of universality for spectrally constrained ReLU networks. The proof relies on finite-data interpolation through an explicit Kirszbraun extension, which we represent using reflected proximal maps associated with convex piecewise-affine functions. We also derive quantitative approximation bounds from our constructive argument, providing explicit estimates for the width and depth required to achieve a prescribed accuracy.

Several directions remain open, some of which are already discussed in Section~\ref{sec:limitations-and-rates}. A broader direction is to extend the framework beyond finite-dimensional Euclidean spaces, particularly to Hilbert spaces and, where suitable extension principles are available, to Banach or metric spaces. Such generalisations could be relevant to operator learning between infinite-dimensional function spaces \cite{kovachki2024operator,nelsen2025operator}, Transformers acting on measures or sequences of varying length \cite{geshkovski2026measure,furuya2026universality}, and geometric deep learning \cite{zaheer2017deep,bronstein2021geometric}.

\bigskip

\section*{Acknowledgements}
T.F. acknowledges funding from JSPS KAKENHI (grants JP24K16949 and 25H01453), JST CREST (JPMJCR24Q5), and JST ASPIRE (JPMJAP2329). C.B.S. acknowledges support from the Royal Society Wolfson Fellowship, the EPSRC Advanced Career Fellowship EP/V029428/1, and the Wellcome Innovator Awards 215733/Z/19/Z and 221633/Z/20/Z. D.M. and C.B.S. acknowledge support from the EPSRC programme grants EP/V026259/1 and EP/Y028783/1, and the EU support through the Marie Sk\l{}odowska-Curie Actions Staff Exchanges project REMODEL, grant agreement 101131557.

\paragraph{AI use declaration}
ChatGPT models (versions 5.6 to 6.2) were used to assist in checking mathematical proofs and identifying notational issues and inconsistencies throughout the manuscript. The authors also interacted extensively with these models in developing the mathematical theory presented in this work. In particular, the idea of using Ces\'aro averages in Proposition~\ref{prop:cesaro} emerged primarily from discussions with GPT-6 Astra, while the construction for approximating the absolute value using ReLU networks in Appendix~\ref{appendix:relu_abs} was derived entirely by GPT-6.2. The authors have reviewed and verified the resulting mathematical arguments and take full responsibility for the content of the manuscript.

\newpage
\bibliographystyle{plain}
\bibliography{references.bib}

@book{bauschke2017convex,
  author    = {Bauschke, Heinz H. and Combettes, Patrick L.},
  title     = {Convex {A}nalysis and {M}onotone {O}perator {T}heory in {H}ilbert {S}paces},
  edition   = {2},
  series    = {CMS Books in Mathematics},
  publisher = {Springer},
  address   = {Cham},
  year      = {2017},
  doi       = {10.1007/978-3-319-48311-5}
}

@book{boyd2004convex,
  author    = {Boyd, Stephen and Vandenberghe, Lieven},
  title     = {Convex {O}ptimization},
  publisher = {Cambridge University Press},
  address   = {Cambridge},
  year      = {2004}
}

@inproceedings{murari2025approximation,
  author    = {Murari, Davide and Furuya, Takashi
               and Sch{\"o}nlieb, Carola-Bibiane},
  title     = {Approximation {T}heory for
               {1-Lipschitz} {ResNets}},
  booktitle = {Advances in Neural Information
               Processing Systems},
  volume    = {38},
  pages     = {142888--142919},
  year      = {2025},
  doi       = {10.52202/085713-4783}
}

@article{sherry,
  author  = {Sherry, Ferdia and Celledoni, Elena and Ehrhardt, Matthias J. and Murari, Davide and Owren, Brynjulf and Sch{\"o}nlieb, Carola-Bibiane},
  title   = {Designing {S}table {N}eural {N}etworks {U}sing {C}onvex {A}nalysis and {ODEs}},
  journal = {Physica D: Nonlinear Phenomena},
  volume  = {463},
  pages   = {134159},
  year    = {2024}
}

@article{kirsz,
  author  = {Azagra, Daniel and Le Gruyer, Erwan and Mudarra, Carlos},
  title   = {Kirszbraun's {T}heorem via an {E}xplicit {F}ormula},
  journal = {Canadian Mathematical Bulletin},
  volume  = {64},
  number  = {1},
  pages   = {142--153},
  year    = {2021}
}

@article{combettes2018monotone,
  author  = {Combettes, Patrick L.},
  title   = {{Monotone Operator Theory in Convex Optimization}},
  journal = {Mathematical Programming},
  volume  = {170},
  number  = {1},
  pages   = {177--206},
  year    = {2018},
  doi     = {10.1007/s10107-018-1303-3}
}

@InProceedings{meunier22a,
  title = 	 {A {D}ynamical {S}ystem {P}erspective for {L}ipschitz {N}eural {N}etworks},
  author =       {Meunier, Laurent and Delattre, Blaise J and Araujo, Alexandre and Allauzen, Alexandre},
  booktitle = 	 {Proceedings of the 39th International Conference on Machine Learning},
  pages = 	 {15484--15500},
  year = 	 {2022},
  editor = 	 {Chaudhuri, Kamalika and Jegelka, Stefanie and Song, Le and Szepesvari, Csaba and Niu, Gang and Sabato, Sivan},
  volume = 	 {162},
  series = 	 {Proceedings of Machine Learning Research},
  month = 	 {17--23 Jul},
  publisher =    {PMLR},
  url = 	 {https://proceedings.mlr.press/v162/meunier22a.html}
}

@INPROCEEDINGS{brauLip,
  author={Prach, Bernd and Brau, Fabio and Buttazzo, Giorgio and Lampert, Christoph H.},
  booktitle={2024 IEEE/CVF Conference on Computer Vision and Pattern Recognition (CVPR)}, 
  title={1-{L}ipschitz {L}ayers {C}ompared: {M}emory, {S}peed, and {C}ertifiable {R}obustness}, 
  year={2024},
  volume={},
  number={},
  pages={24574-24583},
  doi={10.1109/CVPR52733.2024.02320}}

@book{Vershynin_2026,
  author    = {Vershynin, Roman},
  title     = {High-{D}imensional {P}robability: {A}n {I}ntroduction with {A}pplications in {D}ata {S}cience},
  edition   = {2},
  publisher = {Cambridge University Press},
  address   = {Cambridge},
  series    = {Cambridge Series in Statistical and Probabilistic Mathematics},
  year      = {2026}
}

@InProceedings{anil,
  title = 	 {Sorting Out {L}ipschitz {F}unction {A}pproximation},
  author =       {Anil, Cem and Lucas, James and Grosse, Roger},
  booktitle = 	 {Proceedings of the 36th International Conference on Machine Learning},
  pages = 	 {291--301},
  year = 	 {2019},
  editor = 	 {Chaudhuri, Kamalika and Salakhutdinov, Ruslan},
  volume = 	 {97},
  series = 	 {Proceedings of Machine Learning Research},
  month = 	 {09--15 Jun},
  publisher =    {PMLR},
  url = 	 {https://proceedings.mlr.press/v97/anil19a.html},
}

@article{massucco,
  title   = {Deep {N}etwork {T}rainability via
             {P}ersistent {S}ubspace {O}rthogonality},
  author  = {Massucco, Alex and Murari, Davide
             and Sch{\"o}nlieb, Carola-Bibiane},
  journal = {arXiv preprint arXiv:2508.02882v2},
  year    = {2026}
}

@article{neumayer,
  author  = {Neumayer, Sebastian and Goujon, Alexis
             and Bohra, Pakshal and Unser, Michael},
  title   = {Approximation of {L}ipschitz {F}unctions
             {U}sing {D}eep {S}pline {N}eural {N}etworks},
  journal = {SIAM Journal on Mathematics of Data Science},
  volume  = {5},
  number  = {2},
  pages   = {306--322},
  year    = {2023},
  doi     = {10.1137/22M1504573}
}

@article{kovachki2024operator,
  title={{Operator learning: Algorithms and analysis}},
  author={Kovachki, Nikola B and Lanthaler, Samuel and Stuart, Andrew M},
  journal={Handbook of Numerical Analysis},
  volume={25},
  pages={419--467},
  year={2024},
  publisher={Elsevier}
}

@article{nelsen2025operator,
  title={{Operator learning meets inverse problems: A probabilistic perspective}},
  author={Nelsen, Nicholas H and Yang, Yunan},
  journal={arXiv preprint arXiv:2508.20207},
  year={2025}
}

@article{geshkovski2026measure,
  title={Measure-to-measure interpolation using transformers},
  author={Geshkovski, Borjan and Rigollet, Philippe and Ruiz-Balet, Dom{\`e}nec},
  journal={Foundations of Computational Mathematics},
  pages={3045--3094},
  year={2026},
  publisher={Springer},
  volume={26}
}

@article{furuya2026universality,
  title={{Universality and Generalization of Causal Transformers Across Context Lengths}},
  author={Furuya, Takashi and de Hoop, Maarten V and Peyr{\'e}, Gabriel},
  journal={arXiv preprint arXiv:2609.35055},
  year={2026}
}

@article{zaheer2017deep,
  title={Deep sets},
  author={Zaheer, Manzil and Kottur, Satwik and Ravanbakhsh, Siamak and Poczos, Barnabas and Salakhutdinov, Russ R and Smola, Alexander},
  journal={Advances in neural information processing systems},
  volume={30},
  year={2017}
}

@article{bronstein2021geometric,
  title={{Geometric deep learning: Grids, groups, graphs, geodesics, and gauges}},
  author={Bronstein, Michael M and Bruna, Joan and Cohen, Taco and Veli{\v{c}}kovi{\'c}, Petar},
  journal={arXiv preprint arXiv:2104.13478},
  year={2021}
}

@inproceedings{cisse2017parseval,
  author    = {Cisse, Moustapha and Bojanowski, Piotr and Grave, Edouard and Dauphin, Yann and Usunier, Nicolas},
  title     = {{Parseval Networks}: {Improving Robustness to Adversarial Examples}},
  booktitle = {Proceedings of the 34th International Conference on Machine Learning},
  series    = {Proceedings of Machine Learning Research},
  volume    = {70},
  pages     = {854--863},
  year      = {2017},
  publisher = {PMLR},
  url       = {https://proceedings.mlr.press/v70/cisse17a.html}
}

@inproceedings{tsuzuku2018lipschitz,
  author    = {Tsuzuku, Yusuke and Sato, Issei and Sugiyama, Masashi},
  title     = {{Lipschitz-Margin Training}: {Scalable Certification of Perturbation Invariance for Deep Neural Networks}},
  booktitle = {Advances in Neural Information Processing Systems},
  volume    = {31},
  pages     = {6542--6551},
  year      = {2018},
  url       = {https://proceedings.neurips.cc/paper/2018/hash/485843481a7edacbfce101ecb1e4d2a8-Abstract.html}
}

@inproceedings{arjovsky2017wasserstein,
  author    = {Arjovsky, Martin and Chintala, Soumith and Bottou, L{\'e}on},
  title     = {{Wasserstein} {Generative Adversarial Networks}},
  booktitle = {Proceedings of the 34th International Conference on Machine Learning},
  series    = {Proceedings of Machine Learning Research},
  volume    = {70},
  pages     = {214--223},
  year      = {2017},
  publisher = {PMLR},
  url       = {https://proceedings.mlr.press/v70/arjovsky17a.html}
}

@article{hertrich2021convolutional,
  author  = {Hertrich, Johannes and Neumayer, Sebastian and Steidl, Gabriele},
  title   = {Convolutional {P}roximal {N}eural {N}etworks and {Plug-and-Play} {A}lgorithms},
  journal = {Linear Algebra and its Applications},
  volume  = {631},
  pages   = {203--234},
  year    = {2021},
  doi     = {10.1016/j.laa.2021.09.004}
}

@inproceedings{miyato2018spectral,
  author    = {Miyato, Takeru and Kataoka, Toshiki and Koyama, Masanori and Yoshida, Yuichi},
  title     = {Spectral {N}ormalization for {Generative Adversarial Networks}},
  booktitle = {International Conference on Learning Representations},
  year      = {2018},
  url       = {https://openreview.net/forum?id=B1QRgziT-}
}

@inproceedings{tanielian2021approximating,
  author    = {Tanielian, Ugo and Biau, G{\'e}rard},
  title     = {Approximating {Lipschitz} Continuous Functions with {GroupSort} Neural Networks},
  booktitle = {Proceedings of the 24th International Conference on Artificial Intelligence and Statistics},
  series    = {Proceedings of Machine Learning Research},
  volume    = {130},
  pages     = {442--450},
  year      = {2021},
  publisher = {PMLR},
  url       = {https://proceedings.mlr.press/v130/tanielian21a.html}
}

@article{Kirszbraun1934,
author = {Kirszbraun, M.},
journal = {Fundamenta Mathematicae},
language = {ger},
number = {1},
pages = {77-108},
title = {Über die zusammenziehende und {L}ipschitzsche {T}ransformationen},
url = {http://eudml.org/doc/212681},
volume = {22},
year = {1934},
}

@article{chernodub2016,
  author = {Chernodub, Artem and Nowicki, Dimitri},
  title = {Norm-preserving {O}rthogonal {P}ermutation {L}inear {U}nit {A}ctivation {F}unctions ({OPLU})},
  journal = {arXiv preprint arXiv:1604.02313},
  year = {2016}
}

@article{aziznejad2020,
  author = {Aziznejad, Shayan and Gupta, Harshit and Campos, Joaquim and Unser, Michael},
  title = {Deep {N}eural {N}etworks with {T}rainable {A}ctivations and {C}ontrolled {L}ipschitz {C}onstant},
  journal = {IEEE Transactions on Signal Processing},
  volume = {68},
  pages = {4688--4699},
  year = {2020},
  doi = {10.1109/TSP.2020.3014611}
}

@article{ducotterd2024,
  author = {Ducotterd, Stanislas and Goujon, Alexis and Bohra, Pakshal and Perdios, Dimitris and Neumayer, Sebastian and Unser, Michael},
  title = {Improving {L}ipschitz-{C}onstrained {N}eural {N}etworks by {L}earning {A}ctivation {F}unctions},
  journal = {Journal of Machine Learning Research},
  volume = {25},
  number = {65},
  pages = {1--30},
  year = {2024}
}

@inproceedings{gulrajani2017,
  title={Improved Training of {Wasserstein GANs}},
  author={Gulrajani, Ishaan and Ahmed, Faruk and Arjovsky, Martin and Dumoulin, Vincent and Courville, Aaron C.},
  booktitle={Advances in Neural Information Processing Systems},
  volume={30},
  year={2017}
}

@inproceedings{petzka2018,
  title={On the Regularization of {Wasserstein GANs}},
  author={Petzka, Henning and Fischer, Asja and Lukovnikov, Denis},
  booktitle={International Conference on Learning Representations},
  year={2018}
}

@article{pesquet2021,
  title={{Learning Maximally Monotone Operators for Image Recovery}},
  author={Pesquet, Jean-Christophe and Repetti, Audrey and Terris, Matthieu and Wiaux, Yves},
  journal={SIAM Journal on Imaging Sciences},
  volume={14},
  number={3},
  pages={1206--1237},
  year={2021},
  doi={10.1137/20M1387961}
}

@inproceedings{bungert2021,
  title={{CLIP}: {C}heap {Lipschitz} {T}raining of {N}eural {N}etworks},
  author={Bungert, Leon and Raab, Ren{\'e} and Roith, Tim and Schwinn, Leo and Tenbrinck, Daniel},
  booktitle={Scale Space and Variational Methods in Computer Vision},
  pages={307--319},
  publisher={Springer},
  year={2021},
  doi={10.1007/978-3-030-75549-2_25}
}

@article{pauli2022,
  title={{Training Robust Neural Networks Using Lipschitz Bounds}},
  author={Pauli, Patricia and Koch, Anne and Berberich, Julian and Kohler, Paul and Allg{\"o}wer, Frank},
  journal={IEEE Control Systems Letters},
  volume={6},
  pages={121--126},
  year={2022},
  doi={10.1109/LCSYS.2021.3050444}
}

@inproceedings{wang2023,
  title={Direct Parameterization of {Lipschitz}-Bounded Deep Networks},
  author={Wang, Ruigang and Manchester, Ian R.},
  booktitle={Proceedings of the 40th International Conference on Machine Learning},
  series={Proceedings of Machine Learning Research},
  volume={202},
  pages={36093--36110},
  publisher={PMLR},
  year={2023}
}

@article{hong2026closed,
  title={{A Closed-Form Formula for Consistent Lipschitz Regression on Metric Spaces with Sparse Neural Network Realizations}},
  author={Hong, Ruiyang and Ghoukasian, Hrad and Kratsios, Anastasis},
  journal={arXiv preprint arXiv:2609.03129},
  year={2026}
}

@article{prolla1997approximation,
  author  = {Prolla, Jo{\~a}o B. and Navarro, Samuel},
  title   = {{Approximation Results in the Strict Topology}},
  journal = {Annales Math{\'e}matiques Blaise Pascal},
  volume  = {4},
  number  = {2},
  pages   = {61--82},
  year    = {1997}
}

@article{goujon2026universalitycertifiably1lipschitzrelu,
  author  = {Goujon, Alexis},
  title   = {Universality of certifiably {1-Lipschitz ReLU} networks},
  journal = {arXiv preprint arXiv:2611.37762},
  year    = {2026}
}

\appendix

\section{Approximation of the absolute value using \texorpdfstring{$\mathrm{ReLU}$}{ReLU} networks}\label{appendix:relu_abs}
\begin{figure}[!ht]
    \centering
    \includegraphics[width=\textwidth]{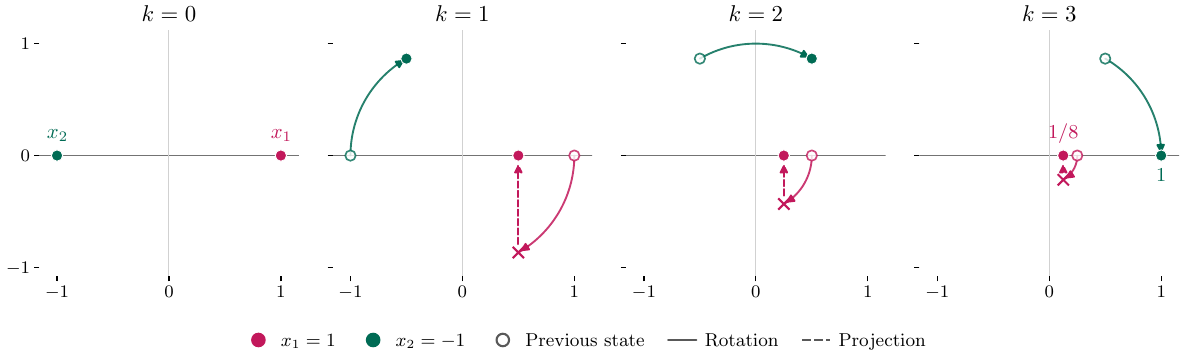}
    \caption{Illustration of the absolute-value approximation for $L=3$, with $x_1=1$ and $x_2=-1$. Each iteration consists of a clockwise rotation followed by the application of $T_R$. The negative input preserves its norm, while the positive input contracts by a factor of $\cos(\pi/L)$ at each iteration.}
    \label{fig:relu_abs}
\end{figure}

We show that standard feedforward $\mathrm{ReLU}$ networks with spectrally constrained affine transformations satisfy the weaker assumption~\textup{(A2$^*$)} introduced in Remark~\ref{remark:weaker_abs}. Fix $R>0$ and an integer $L\geq 2$. Set $\theta=\pi/L$ and consider the clockwise rotation matrix
\[
    W_\theta=
    \begin{pmatrix}
        \cos\theta & \sin\theta\\
        -\sin\theta & \cos\theta
    \end{pmatrix}.
\]
Let $e_1=(1,0)^\top$ and define the nonexpansive map
\[
    T_R(z):=\mathrm{ReLU}(z+Re_1)-Re_1.
\]
For every $z\in\R^2$ with $\|z\|_2\leq R$, we have $T_R(z)=(z_1,\max\{z_2,0\})^\top$. For $x\in[-R,R]$, consider the recurrence
\[
    z_0=xe_1,\qquad z_{k+1}=T_R(W_\theta z_k),\qquad k=0,\ldots,L-1.
\]
Since $T_R(0)=0$ and both $T_R$ and $W_\theta$ are nonexpansive, we have $\|z_k\|_2\leq R$ for every $k$. If $x\geq0$, $\mathrm{ReLU}$ sets the second component of $W_\theta z_k$ to zero at every iteration. If $x<0$, the rotated vectors remain in the upper half-plane throughout the recurrence, and hence $T_R$ acts as the identity on them. Consequently, by induction,
\[
    z_k=
    \begin{cases}
        x\cos^k(\theta)e_1, & x\geq0,\\
        W_\theta^kxe_1, & x<0.
    \end{cases}
\]
Since $W_\theta^L=-I_2$, the linear readout $N_L(x):=e_1^\top z_L$ yields, for $x\in[-R,R]$,
\[
    N_L(x)=
    \begin{cases}
        x\cos^L(\pi/L), & x\geq0,\\
        -x, & x<0.
    \end{cases}
\]
Figure~\ref{fig:relu_abs} illustrates the construction for $L=3$ and two inputs of opposite sign.

By Bernoulli's inequality $(1+s)^r\ge 1+rs$, $r\ge 1$ integer and $s\ge -1$ real, with $s=\cos(\pi/L)-1$, we recover that $1+s=\cos(\pi/L)$, and hence
\[
(1+s)^L=\cos^L\left(\frac{\pi}{L}\right)\ge 1+L\left(\cos\left(\frac{\pi}{L}\right)-1\right)\implies 1-\cos^L\left(\frac{\pi}{L}\right) \le L\left(1-\cos\left(\frac{\pi}{L}\right)\right).
\]
Combining this with the bound $1-\cos(t)\leq t^2/2$, we obtain
\[
\sup_{x\in[-R,R]}|N_L(x)-|x||=R\left(1-\cos^L\left(\frac{\pi}{L}\right)\right)\leq RL\left(1-\cos\left(\frac{\pi}{L}\right)\right)\leq\frac{R\pi^2}{2L}.
\]
By merging consecutive affine transformations, the recurrence defining $N_L$, together with the initial embedding and the final readout, can be realised by a $\mathrm{ReLU}$ network of width two and $L$ hidden layers. All the resulting weight matrices have spectral norm one. Since $R>0$ is arbitrary, this construction establishes uniform approximation of the absolute value on compact sets, thereby verifying assumption~\textup{(A2$^*$)}.

\end{document}